\documentclass[11pt]{article}

\usepackage[final]{acl}

\usepackage{times}
\usepackage{latexsym}

\usepackage[T1]{fontenc}

\usepackage[utf8]{inputenc}

\usepackage{microtype}

\usepackage{inconsolata}

\usepackage{graphicx}
\usepackage{booktabs}
\usepackage{multirow}
\usepackage{subcaption}
\usepackage{array}
\usepackage[table]{xcolor}
\usepackage{amsmath}

\title{Beyond Accuracy: Evaluating Evidence Preservation under Visual Token Pruning in MLLMs}

\author{
 \textbf{Kahyeon Kim\textsuperscript{1}},
 \textbf{Byeonggeuk Lim\textsuperscript{2}}\thanks{Currently at KETI, banggeuk@keti.re.kr},
 \textbf{YoungBin Kim\textsuperscript{2}}
\\
\\
 \textsuperscript{1}Department of Artificial Intelligence, Chung-Ang University, \\
 \textsuperscript{2}Graduate School of Advanced Imaging Science, Multimedia \& Film, Chung-Ang University
\\
  \texttt{\{kahyun0817, banggeuk, ybkim85\}@cau.ac.kr}
}

\begin{document}
\maketitle
\begin{abstract}
Multimodal large language models (MLLMs) achieve strong performance across vision--language tasks, but processing hundreds of visual tokens incurs substantial inference cost. Visual token pruning reduces this overhead, yet current evaluations mainly focus on aggregate accuracy and efficiency. This leaves an important question unanswered: does pruning preserve question-relevant visual evidence associated with correct prediction? We study this from an evidence-centric perspective by aligning retained tokens with scene-graph, OCR, and object annotations. Using token-count-matched restoration of dropped evidence and non-evidence tokens, we test whether evidence loss contributes to pruning-induced errors. Across multiple pruning methods, token budgets, and MLLMs, restoring evidence yields substantially greater recovery than restoring the same number of non-evidence tokens, while similar task accuracy can conceal markedly different evidence-preservation behavior. Our findings highlight evidence preservation as an important complementary criterion for evaluating visual token pruning.
\end{abstract}

\section{Introduction}

Multimodal large language models (MLLMs) achieve strong performance across vision--language tasks, but processing hundreds of visual tokens incurs substantial inference cost~\cite{liu2024improved,bai2025qwen25vltechnicalreport}. Visual token pruning reduces this overhead by retaining a subset of informative tokens. Since FastV~\cite{chen2024image}, pruning strategies have evolved from attention- or saliency-based selection~\cite{deng2026scope} to query-guided relevance~\cite{guo-etal-2025-crop}, redundancy- and diversity-aware selection~\cite{wen-etal-2025-stop,alvar2025divprune}, and hybrid criteria~\cite{zhang2026beyond,oh2026anchorprunerelevanceanchoredcontextualexpansion}. Recent analyses further show that token importance varies across layers, importance-based selection may underperform random pruning, and aggregate performance can hide localization or spatial-grounding degradation~\cite{wang2025token,endo2025feather,chien2025grounding}.

\begin{figure*}[t]
    \centering
    \includegraphics[width=0.9\textwidth]{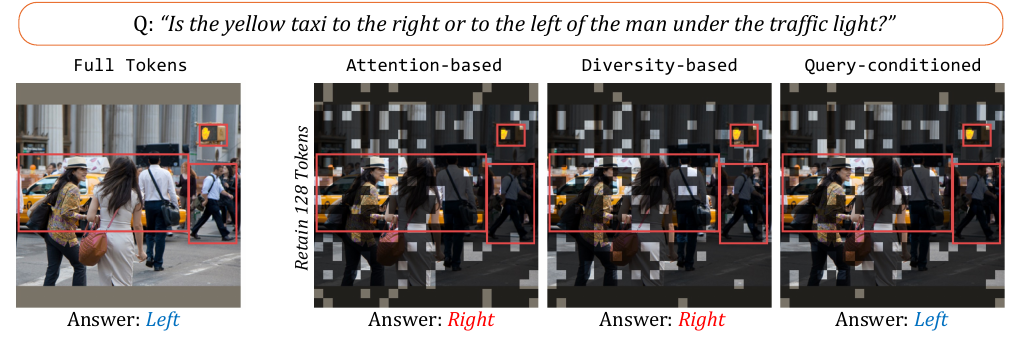}
    \caption{GQA example of evidence loss under visual token pruning. The attention-based, diversity-based, and query-conditioned settings correspond to VisionZip$^\prime$, DivPrune, and AnchorPrune, respectively, where VisionZip$^\prime$ denotes VisionZip with token merging disabled to preserve token-to-region traceability. At a pruning budget of $K=128$, the attention- and diversity-based selections produce incorrect predictions, while the query-conditioned selection remains correct despite incomplete evidence preservation. Red boxes denote question-relevant evidence regions, and visible patches indicate retained visual tokens.}
    \label{fig:motivation}
\end{figure*}

However, these analyses do not directly test whether retained tokens preserve the question-relevant visual evidence needed to answer. Such evidence can include answer-bearing regions and supporting objects, text, and relational cues. For example, answering ``What color is the bag carried by the woman next to the man?'' requires preserving the man, woman, and bag; removing the man can break the relational chain despite not containing the answer itself. As illustrated in Fig.~\ref{fig:motivation}, pruning can fail after dropping such supporting evidence. This raises a broader question: does pruning preserve the visual evidence supporting its predictions?

We present a controlled diagnostic protocol for evaluating visual token pruning through question-relevant evidence aligned with scene-graph, OCR, and object annotations. By comparing token-count-matched restoration of dropped evidence and non-evidence tokens, we examine the functional relevance of annotated evidence to pruning-induced errors. We further assess whether aggregate task accuracy adequately characterizes token- and region-level evidence preservation.

Our analysis yields two main findings: (1) when pruning drops question-relevant evidence, restoring it recovers failures substantially more effectively than restoring matched non-evidence tokens; and (2) task accuracy does not fully reflect evidence preservation, as methods with similar accuracy can exhibit different token- and region-level preservation behavior. Additional analysis of when evidence loss is most consequential is provided in Appendix~\ref{app:rq3_subgroups}.

\section{Related Work}

Visual token pruning reduces MLLM inference cost by retaining only a subset of visual tokens. Existing methods vary in pruning location and selection criterion, including attention-based pruning~\cite{chen2024image,lin2025boosting}, adaptive layer-wise pruning~\cite{xing2024pyramiddrop}, redundancy- or diversity-aware selection~\cite{yang2025visionzip,zhang2025beyond,wen-etal-2025-stop,alvar2025divprune}, and hybrid approaches combining relevance with complementary information~\cite{deng2026scope,zhang2026beyond,oh2026anchorprunerelevanceanchoredcontextualexpansion}. Recent surveys provide broader taxonomies of these design choices and their evaluation protocols~\cite{yuan-etal-2026-reducing}.

Beyond proposing new pruning criteria, recent studies have questioned how visual token compression should be evaluated. Wen et al.~\cite{wen-etal-2025-token} show that importance-based pruning can underperform random selection and question the reliability of commonly used token-importance criteria. Liao et al.~\cite{liao-etal-2026-using} further identify a mismatch between general-purpose MLLM benchmarks and the evaluation of visual token compression, showing that aggregate benchmark performance may not adequately characterize compression behavior. Other analyses reveal localization or spatial-grounding degradation that can be obscured by aggregate task performance~\cite{endo2025feather,chien2025grounding}, motivating more information-preserving strategies~\cite{chen2026one,sun2026hi}. Complementary to benchmark-level analyses, we evaluate pruning at the level of question-relevant visual evidence, examining whether annotated evidence is preserved and whether its loss contributes to pruning-induced errors.

\begin{table*}[t]
\centering
\small
\setlength{\tabcolsep}{4.5pt}
\renewcommand{\arraystretch}{1.08}
\begin{tabular}{l l ccc | ccc}
\toprule
\multirow{2}{*}{Dataset}
& \multirow{2}{*}{Method}
& \multicolumn{3}{c}{RQ1: Failure Analysis}
& \multicolumn{3}{c}{RQ2: Evidence Preservation} \\
\cmidrule(lr){3-5}
\cmidrule(lr){6-8}
&
& Fail. $n$
& Any Ev.-Drop (\%)
& Gap (pp)
& Acc. (\%)
& Ret. (\%)
& Region Surv. (\%) \\
\midrule

\multirow{10}{*}{GQA}
& \multicolumn{7}{c}{\cellcolor{gray!15}\textit{Pruning Budget $K=128$}} \\
& Random
& 479 & 100.0 & 45.2
& -- & -- & -- \\
& VisionZip$^\prime$\,{\scriptsize \texttt{(CVPR25)}}
& 430 & 97.0 & 38.0
& 64.4 & 41.3 & 89.5 \\
& DivPrune\,{\scriptsize \texttt{(CVPR25)}}
& 350 & 98.6 & 32.9
& 65.7 & 36.9 & 91.5 \\
& AnchorPrune\,{\scriptsize \texttt{(ECCV26)}}
& 311 & 92.6 & 21.2
& 66.4 & 47.2 & 95.6 \\
\cmidrule(lr){2-8}

& \multicolumn{7}{c}{\cellcolor{gray!15}\textit{Pruning Budget $K=64$}} \\
& Random
& 709 & 100.0 & 51.1
& -- & -- & -- \\
& VisionZip$^\prime$\,{\scriptsize \texttt{(CVPR25)}}
& 680 & 98.4 & 44.2
& 60.1 & 24.3 & 74.9 \\
& DivPrune\,{\scriptsize \texttt{(CVPR25)}}
& 504 & 99.2 & 36.3
& 63.3 & 19.3 & 80.6 \\
& AnchorPrune\,{\scriptsize \texttt{(ECCV26)}}
& 426 & 97.2 & 28.9
& 64.8 & 31.0 & 89.0 \\
\midrule

\multirow{5}{*}{TextVQA}
& \multicolumn{7}{c}{\cellcolor{gray!15}\textit{Pruning Budget $K=64$}} \\
& Random
& 1,660 & 99.6 & 82.3
& -- & -- & -- \\
& VisionZip$^\prime$\,{\scriptsize \texttt{(CVPR25)}}
& 72 & 80.6 & 47.6
& 49.0 & 64.0 & 90.1 \\
& DivPrune\,{\scriptsize \texttt{(CVPR25)}}
& 118 & 95.8 & 66.2
& 44.6 & 45.3 & 89.6 \\
& AnchorPrune\,{\scriptsize \texttt{(ECCV26)}}
& 60 & 75.0 & 45.8
& 49.9 & 64.8 & 94.6 \\
\midrule

\multirow{5}{*}{COCO-ObjExist}
& \multicolumn{7}{c}{\cellcolor{gray!15}\textit{Pruning Budget $K=64$}} \\
& Random
& 14,857 & 99.8 & 85.5
& -- & -- & -- \\
& VisionZip$^\prime$\,{\scriptsize \texttt{(CVPR25)}}
& 2,554 & 99.1 & 76.9
& 69.7 & 33.9 & 84.5 \\
& DivPrune\,{\scriptsize \texttt{(CVPR25)}}
& 675 & 98.8 & 72.3
& 84.7 & 24.3 & 92.6 \\
& AnchorPrune\,{\scriptsize \texttt{(ECCV26)}}
& 251 & 95.6 & 41.9
& 87.8 & 48.7 & 96.3 \\
\bottomrule
\end{tabular}

\caption{
RQ1 failure analysis and RQ2 evidence-preservation results with LLaVA-1.5-7B. For RQ1, Fail. $n$ denotes the number of pruning-induced failures, Any Ev.-Drop the fraction of these failures in which at least one annotated evidence token is dropped, and Gap the answer-recovery difference between evidence restoration and token-count-matched non-evidence restoration. For RQ2, Acc., Ret., and Region Surv. denote task accuracy, mean union-based evidence-token retention (the fraction of retained tokens in the union of annotated evidence regions), and the fraction of examples for which every annotated evidence region retains at least one visual token, respectively. VisionZip$^\prime$ denotes VisionZip with token merging disabled. Random is used only as an RQ1 control. For TextVQA and COCO-ObjExist, Fail. $n$ counts
question--seed instances over five seeds and may exceed the subset size, while GQA uses seed 0.
}
\label{tab:rq1_rq2}
\end{table*}

\section{Experimental Setup}

\subsection{Models, Datasets, and Pruning Methods}
We evaluate LLaVA-1.5-7B on GQA~\cite{hudson2019gqa}, TextVQA~\cite{singh2019towards}, and COCO-ObjExist, a 14,712-question positive object-existence subset constructed from COCO val2014~\cite{lin2014microsoft} using the POPE question template~\cite{li-etal-2023-evaluating}. COCO-ObjExist uses independent sampling rather than the official POPE splits
and, being positive-only, serves as a positive-class diagnostic rather than a balanced object-existence benchmark. Qwen2.5-VL-7B~\cite{bai2025qwen25vltechnicalreport} is additionally evaluated on GQA. We compare Random, VisionZip$^\prime$~\cite{yang2025visionzip},
DivPrune~\cite{alvar2025divprune}, and
AnchorPrune~\cite{oh2026anchorprunerelevanceanchoredcontextualexpansion}, representing attention-based,
diversity-based, and query-conditioned pruning criteria.
VisionZip$^\prime$ denotes VisionZip with token merging disabled to
preserve token-level traceability. GQA uses $K\in\{64,128\}$, while TextVQA and COCO-ObjExist use $K=64$. Further implementation details are provided in Appendix~\ref{app:experimental_details}.

\subsection{Evidence Annotation}
We construct question-relevant evidence from dataset annotations. For GQA, we use scene-graph objects linked to the question program and answer; for TextVQA, the OCR region uniquely matching the canonical answer; and for COCO-ObjExist, the annotated region of the queried object. Examples with unresolved evidence or regions mapping to no visual token are excluded, and the remaining regions are mapped to the model-specific visual-token grid. Further details are provided in Appendix~\ref{app:evidence_construction} and Appendix~\ref{app:evidence_validation}.

\section{Results and Analysis}
\subsection{RQ1: Does Evidence Loss Contribute to Pruning-Induced Errors?}
\label{sec:rq1}

\paragraph{Evidence-loss prevalence.}
We first examine how often pruning-induced failures involve the loss of annotated evidence. We define a pruning-induced failure as an example answered correctly with the full visual tokens but incorrectly after pruning. Among these failures, we measure the \emph{evidence-loss prevalence}, defined as the fraction in which at least one annotated evidence token is removed. Importantly, this prevalence is computed over all pruning-induced failures, before conditioning on restoration eligibility.

As shown in Tab.~\ref{tab:rq1_rq2}, evidence loss accounts for a large fraction of pruning-induced failures. For learned pruning methods, the prevalence ranges from 92.6--99.2\% on GQA, 75.0--95.8\% on TextVQA, and 95.6--99.1\% on COCO-ObjExist. Thus, evidence loss is common across pruning criteria and is not an artifact of selecting only restoration-eligible failures.

\paragraph{Severity of evidence loss.}
The binary Any Ev.-Drop metric can saturate under aggressive pruning, as dropping even a single evidence token counts as evidence loss. We therefore also measure the fraction of annotated evidence tokens removed in each pruning-induced failure. On GQA, the mean evidence-drop fraction ranges from 71.0--81.7\% at $K=64$ and 55.0--65.9\% at $K=128$ cross non-random pruning methods, revealing differences obscured by the binary metric. 
A size-matched random-set control further confirms that the binary metric is prone to saturation, whereas the graded measure reveals differences in how much evidence is removed (Appendix~\ref{app:graded_evidence_drop}).

\paragraph{Matched restoration.}
We next test whether the dropped evidence contributes to these errors. Starting from the same pruned token set, we restore either dropped evidence tokens or an equal number of dropped non-evidence tokens. Their difference in answer recovery defines the \emph{restoration gap}. Nearly all evidence-loss failures are eligible for this matched intervention: 100\% on GQA and TextVQA and 99.6--99.9\% on COCO-ObjExist.

Evidence restoration consistently yields higher recovery than token-count-matched non-evidence restoration. Across non-random pruning methods, the restoration gap ranges from 21.2--44.2 pp on GQA, 45.8--66.2 pp on TextVQA, and 41.9--76.9 pp on COCO-ObjExist. Random pruning shows the same pattern, with gaps of 45.2--51.1 pp on GQA, 82.3 pp on TextVQA, and 85.5 pp on COCO-ObjExist. Paired cluster-bootstrap 95\% confidence intervals exclude zero for all primary restoration gaps. The same restoration advantage is observed with Qwen2.5-VL-7B on GQA, with gaps of 45.0--64.8 pp across pruning methods and budgets. Detailed recovery rates, eligible counts, restoration sizes, and confidence intervals are reported in Appendix~\ref{app:rq1_detailed}, with Qwen2.5-VL results in Appendix~\ref{app:qwen_restoration}.

\paragraph{Takeaway.}
Together, these results separate the prevalence of evidence loss from its functional contribution to pruning errors. Evidence loss occurs in a large share of pruning-induced failures, and when it occurs, restoring the dropped evidence is consistently more effective than restoring an equal number of other visual tokens. This suggests that pruning errors depend not only on how many tokens are removed, but also on which visual evidence is discarded.

\subsection{RQ2: Does Better Task Performance Imply Better Evidence Preservation?}
\label{sec:rq2}

\paragraph{Measuring evidence preservation.}
Having established that evidence loss contributes to pruning-induced failures, we next ask whether better task performance also implies better preservation of question-relevant visual evidence. For each question $q$, we define evidence retention as
\[
\mathrm{Ret}(q)=\frac{|E_q\cap S_q|}{|E_q|},
\]
where $E_q$ and $S_q$ denote the evidence and retained-token sets, respectively. We additionally report \emph{region survival}, which measures whether every annotated evidence region retains at least one visual token after pruning. Evidence retention captures how much annotated evidence remains at the token level, whereas region survival asks whether each evidence region remains represented at all. This distinction avoids treating full token-level coverage of an evidence region as necessary for preservation.

\paragraph{Accuracy vs. evidence preservation.}
As shown in Tab.~\ref{tab:rq1_rq2}, task accuracy does not consistently track evidence preservation. The mismatch is clearest on COCO-ObjExist, where accuracy reflects a positive-class diagnostic rather than a balanced object-existence benchmark. DivPrune achieves 84.7\% accuracy while retaining only 24.3\% of evidence tokens, whereas AnchorPrune reaches 87.8\% accuracy with substantially higher retention of 48.7\%. Their region-survival rates are also high but distinct (92.6\% vs.\ 96.3\%), further illustrating different evidence-preservation profiles despite relatively strong task performance.

TextVQA exhibits a related pattern. VisionZip$^\prime$ and AnchorPrune achieve nearly identical accuracy (49.0\% vs.\ 49.9\%) and token retention (64.0\% vs.\ 64.8\%), yet AnchorPrune preserves all annotated evidence regions more frequently (94.6\% vs.\ 90.1\%). This indicates that comparable aggregate accuracy can mask differences in whether the answer-bearing OCR region remains represented after pruning.

GQA shows a closer correspondence between task performance and evidence preservation, especially at the larger budget, but the metrics remain complementary. At $K=128$, DivPrune and AnchorPrune achieve similar accuracy (65.7\% vs.\ 66.4\%), yet differ by 10.3 pp in union-based evidence retention (36.9\% vs.\ 47.2\%). Their region-survival rates are 91.5\% and 95.6\%, respectively. At $K=64$, AnchorPrune retains 31.0\% of evidence tokens with 89.0\% region survival, compared with 19.3\% and 80.6\% for DivPrune.

\paragraph{Takeaway.}
Overall, task accuracy and evidence preservation provide complementary views of pruning quality. Although they may be positively associated, methods with similar accuracy can exhibit substantial differences in evidence retention, highlighting the diagnostic value of evidence-preservation metrics beyond aggregate performance. Appendix~\ref{app:retention_sensitivity} further shows that partial evidence loss remains common even among correct predictions.

\subsection{Implications for Visual Token Pruning}
Taken together, our results show that task accuracy provides an incomplete view of pruning quality. Evidence loss contributes to a large share of pruning-induced failures, while methods with similar task performance can differ in token- and region-level evidence preservation. These findings motivate pruning methods that explicitly account for question-relevant evidence, for example, by incorporating evidence coverage into training objectives or token-selection criteria. They also support evaluations that consider evidence preservation alongside task accuracy. We further examine variation across question characteristics in Appendix~\ref{app:rq3_subgroups}.

\section{Conclusion}
We presented an evidence-centric evaluation of visual token pruning in MLLMs. Evidence loss occurs in a large share of pruning-induced failures, and restoring dropped evidence is consistently more effective than restoring matched non-evidence tokens. We further find that task accuracy does not fully reflect token- and region-level evidence preservation. These findings highlight evidence preservation as a complementary criterion for visual token pruning evaluation.

\section*{Limitations}

Our evidence definitions rely on dataset annotations and may not capture all visual information that contributes to a model's prediction. In particular, OCR and object annotations provide narrower evidence signals than the relational supervision available in GQA. Our analysis is conducted on evidence-filtered evaluation subsets, including a stratified diagnostic subset of GQA, rather than on the full benchmark populations. Finally, although the controlled interventions establish the functional relevance of annotated evidence, they do not imply that the annotations constitute the unique or complete evidence used by the model. Our evaluation focuses on hard token-selection settings that preserve token-to-region traceability. Extending the protocol to token merging, broader architectures, model scales, and datasets remains future work. 
Moreover, RQ2 examines a limited number of pruning methods and token budgets. Our findings therefore demonstrate complementary diagnostic value at the evaluated operating points rather than a general lack of correlation between task accuracy and evidence preservation.

\section*{Acknowledgments}
This work was supported by the Institute of Information \& Communications Technology Planning \& Evaluation (IITP) grant funded by the Ministry of Science and ICT (MSIT), Korea (RS-2021-II211341, Artificial Intelligence Graduate School Program, Chung-Ang University), and by the National Research Foundation of Korea (NRF) grants funded by MSIT (RS-2025-00556246 and RS-2021-NR057239).


\bibliography{custom}

@inproceedings{liu2024improved,
  title={Improved baselines with visual instruction tuning},
  author={Liu, Haotian and Li, Chunyuan and Li, Yuheng and Lee, Yong Jae},
  booktitle={2024 IEEE/CVF Conference on Computer Vision and Pattern Recognition (CVPR)},
  pages={26286--26296},
  year={2024},
  organization={IEEE}
}

@inproceedings{chen2024image,
  title={An image is worth 1/2 tokens after layer 2: Plug-and-play inference acceleration for large vision-language models},
  author={Chen, Liang and Zhao, Haozhe and Liu, Tianyu and Bai, Shuai and Lin, Junyang and Zhou, Chang and Chang, Baobao},
  booktitle={European Conference on Computer Vision},
  pages={19--35},
  year={2024},
  organization={Springer}
}

@inproceedings{zhang2025beyond,
  title={Beyond text-visual attention: Exploiting visual cues for effective token pruning in vlms},
  author={Zhang, Qizhe and Cheng, Aosong and Lu, Ming and Zhang, Renrui and Zhuo, Zhiyong and Cao, Jiajun and Guo, Shaobo and She, Qi and Zhang, Shanghang},
  booktitle={2025 IEEE/CVF International Conference on Computer Vision (ICCV)},
  pages={20857--20867},
  year={2025},
  organization={IEEE}
}

@inproceedings{yang2025visionzip,
  title={Visionzip: Longer is better but not necessary in vision language models},
  author={Yang, Senqiao and Chen, Yukang and Tian, Zhuotao and Wang, Chengyao and Li, Jingyao and Yu, Bei and Jia, Jiaya},
  booktitle={2025 IEEE/CVF Conference on Computer Vision and Pattern Recognition (CVPR)},
  pages={19792--19802},
  year={2025},
  organization={IEEE}
}

@inproceedings{guo-etal-2025-crop,
    title = "{CROP}: Contextual Region-Oriented Visual Token Pruning",
    author = "Guo, Jiawei  and
      Zhai, Feifei  and
      Jian, Pu  and
      Wei, Qianrun  and
      Zhou, Yu",
    booktitle = "Proceedings of the 2025 Conference on Empirical Methods in Natural Language Processing",
    year = "2025",
    doi = "10.18653/v1/2025.emnlp-main.492",
    pages = "9756--9772"
}

@inproceedings{wen-etal-2025-stop,
    title = "Stop Looking for ``Important Tokens'' in Multimodal Language Models: Duplication Matters More",
    author = "Wen, Zichen  and
      Gao, Yifeng  and
      Wang, Shaobo  and
      Zhang, Junyuan  and
      Zhang, Qintong  and
      Li, Weijia  and
      He, Conghui  and
      Zhang, Linfeng",
    booktitle = "Proceedings of the 2025 Conference on Empirical Methods in Natural Language Processing",
    year = "2025",
    publisher = "Association for Computational Linguistics",
    doi = "10.18653/v1/2025.emnlp-main.505",
    pages = "9961--9980",
}

@article{zhang2026beyond,
  title={Beyond attention or similarity: Maximizing conditional diversity for token pruning in mllms},
  author={Zhang, Qizhe and Liu, Mengzhen and Li, Lichen and Lu, Ming and Zhang, Yuan and Pan, Junwen and She, Qi and Zhang, Shanghang},
  journal={Advances in Neural Information Processing Systems},
  volume={38},
  pages={25438--25468},
  year={2026}
}

@inproceedings{oh2026anchorprunerelevanceanchoredcontextualexpansion,
      title={AnchorPrune: Relevance-Anchored Contextual Expansion for Visual Token Pruning}, 
      author={Kyuan Oh and Bumsoo Kim},
      booktitle={European Conference on Computer Vision},
      year={2026}
}

@inproceedings{wen-etal-2025-token,
    title = "Token Pruning in Multimodal Large Language Models: Are We Solving the Right Problem?",
    author = "Wen, Zichen  and
      Gao, Yifeng  and
      Li, Weijia  and
      He, Conghui  and
      Zhang, Linfeng",
    booktitle = "Findings of the Association for Computational Linguistics: ACL 2025",
    year = "2025",
    publisher = "Association for Computational Linguistics",
    doi = "10.18653/v1/2025.findings-acl.802",
    pages = "15537--15549"
}

@article{wang2025token,
  title={When Token Pruning is Worse than Random: Understanding Visual Token Information in VLLMs},
  author={Wang, Yahong and Wu, Juncheng and Ni, Zhangkai and Yang, Longzhen and Liu, Yihang and Yang, Chengmei and Wen, Ying and He, Lianghua and Tang, Xianfeng and Liu, Hui and others},
  journal={CVPR},
  year={2026}
}

@inproceedings{endo2025feather,
  title={Feather the throttle: Revisiting visual token pruning for vision-language model acceleration},
  author={Endo, Mark and Wang, Xiaohan and Yeung-Levy, Serena},
  booktitle={2025 IEEE/CVF International Conference on Computer Vision (ICCV)},
  pages={22826--22835},
  year={2025},
  organization={IEEE}
}

@article{chien2025grounding,
  title={Grounding-aware token pruning: Recovering from drastic performance drops in visual grounding caused by pruning},
  author={Chien, Tzu-Chun and Lin, Chieh-Kai and Tsai, Shiang-Feng and Lai, Ruei-Chi and Chen, Hung-Jen and Sun, Min},
  journal={arXiv preprint arXiv:2506.21873},
  year={2025}
}

@inproceedings{lin2025boosting,
  title={Boosting multimodal large language models with visual tokens withdrawal for rapid inference},
  author={Lin, Zhihang and Lin, Mingbao and Lin, Luxi and Ji, Rongrong},
  booktitle={Proceedings of the AAAI Conference on Artificial Intelligence},
  volume={39},
  number={5},
  pages={5334--5342},
  year={2025}
}

@article{xing2024pyramiddrop,
  title={Pyramiddrop: Accelerating your large vision-language models via pyramid visual redundancy reduction},
  author={Xing, Long and Huang, Qidong and Dong, Xiaoyi and Lu, Jiajie and Zhang, Pan and Zang, Yuhang and Cao, Yuhang and He, Conghui and Wang, Jiaqi and Wu, Feng and others},
  journal={CVPR},
  year={2025}
}

@article{deng2026scope,
  title={Scope: Saliency-coverage oriented token pruning for efficient multimodel llms},
  author={Deng, Jinhong and Li, Wen and Zhou, Joey Tianyi and He, Yang},
  journal={Advances in Neural Information Processing Systems},
  volume={38},
  pages={161527--161552},
  year={2026}
}

@inproceedings{chen2026one,
  title={One Layer's Trash is Another Layer's Treasure: Adaptive Layer-wise Visual Token Selection in LVLMs},
  author={Chen, Yongru and Zhang, Kai and Zong, Zeliang and Lu, Yuchen and Tan, Wenming and Ren, Ye and Hu, Jilin},
  booktitle={Proceedings of the IEEE/CVF Conference on Computer Vision and Pattern Recognition},
  year={2026}
}

@inproceedings{sun2026hi,
  title={Hi-Lo Prune: Look at What You'll Lose before Pruning with Hierarchical Token Selection},
  author={Sun, Zixun and Dong, Yubo and Fan, Hehe and Yang, Yi},
  booktitle={Proceedings of the IEEE/CVF Conference on Computer Vision and Pattern Recognition},
  pages={31941--31951},
  year={2026}
}

@inproceedings{hudson2019gqa,
  title={Gqa: A new dataset for real-world visual reasoning and compositional question answering},
  author={Hudson, Drew A and Manning, Christopher D},
  booktitle={2019 IEEE/CVF Conference on Computer Vision and Pattern Recognition (CVPR)},
  pages={6693--6702},
  year={2019}
}

@inproceedings{singh2019towards,
  title={Towards vqa models that can read},
  author={Singh, Amanpreet and Natarajan, Vivek and Shah, Meet and Jiang, Yu and Chen, Xinlei and Batra, Dhruv and Parikh, Devi and Rohrbach, Marcus},
  booktitle={2019 IEEE/CVF Conference on Computer Vision and Pattern Recognition (CVPR)},
  pages={8309--8318},
  year={2019},
  organization={IEEE}
}

@inproceedings{li-etal-2023-evaluating,
    title = "Evaluating Object Hallucination in Large Vision-Language Models",
    author = "Li, Yifan  and
      Du, Yifan  and
      Zhou, Kun  and
      Wang, Jinpeng  and
      Zhao, Xin  and
      Wen, Ji-Rong",
    booktitle = "Proceedings of the 2023 Conference on Empirical Methods in Natural Language Processing",
    year = "2023",
    publisher = "Association for Computational Linguistics",
    doi = "10.18653/v1/2023.emnlp-main.20",
    pages = "292--305"
}

@inproceedings{alvar2025divprune,
  title={Divprune: Diversity-based visual token pruning for large multimodal models},
  author={Alvar, Saeed Ranjbar and Singh, Gursimran and Akbari, Mohammad and Zhang, Yong},
  booktitle={2025 IEEE/CVF Conference on Computer Vision and Pattern Recognition (CVPR)},
  pages={9392--9401},
  year={2025},
  organization={IEEE}
}

@misc{bai2025qwen25vltechnicalreport,
      title={Qwen2.5-VL Technical Report}, 
      author={Shuai Bai and Keqin Chen and Xuejing Liu and Jialin Wang and Wenbin Ge and Sibo Song and Kai Dang and Peng Wang and Shijie Wang and Jun Tang and Humen Zhong and Yuanzhi Zhu and Mingkun Yang and Zhaohai Li and Jianqiang Wan and Pengfei Wang and Wei Ding and Zheren Fu and Yiheng Xu and Jiabo Ye and Xi Zhang and Tianbao Xie and Zesen Cheng and Hang Zhang and Zhibo Yang and Haiyang Xu and Junyang Lin},
      year={2025},
      eprint={2502.13923},
      archivePrefix={arXiv},
}

@inproceedings{yuan-etal-2026-reducing,
    title = "Reducing Token Redundancy in {LVLM}s: A Systematic Review of Token Pruning Methods",
    author = "Yuan, Hanzhang  and
      Hu, Mengxuan  and
      Zhang, Wenhao  and
      Wang, Tianlong  and
      Zhou, Zhongliang  and
      Lu, Jiasen  and
      Li, Sheng",
    booktitle = "Proceedings of the 64th Annual Meeting of the {A}ssociation for {C}omputational {L}inguistics (Volume 1: Long Papers)",
    year = "2026",
    publisher = "Association for Computational Linguistics",
    doi = "10.18653/v1/2026.acl-long.328",
    pages = "7231--7251",
}

@inproceedings{liao-etal-2026-using,
    title = "Are We Using the Right Benchmark: An Evaluation Framework for Visual Token Compression Methods",
    author = "Liao, Chenfei  and
      Wang, Wensong  and
      Wen, Zichen  and
      Zheng, Xu  and
      Wang, Yiyu  and
      He, Haocong  and
      Lyu, Yuanhuiyi  and
      Jiang, Lutao  and
      Zou, Xin  and
      Fu, Yuqian  and
      Ren, Bin  and
      Zhang, Linfeng  and
      Hu, Xuming",
    booktitle = "Proceedings of the 64th Annual Meeting of the {A}ssociation for {C}omputational {L}inguistics (Volume 1: Long Papers)",
    year = "2026",
    publisher = "Association for Computational Linguistics",
    doi = "10.18653/v1/2026.acl-long.195",
    pages = "4236--4253",
}

@inproceedings{lin2014microsoft,
  title={Microsoft coco: Common objects in context},
  author={Lin, Tsung-Yi and Maire, Michael and Belongie, Serge and Hays, James and Perona, Pietro and Ramanan, Deva and Doll{\'a}r, Piotr and Zitnick, C Lawrence},
  booktitle={European conference on computer vision},
  pages={740--755},
  year={2014},
  organization={Springer}
}

\appendix

\section{Experimental Details}
\label{app:experimental_details}

\subsection{Models}
\label{app:models}

We evaluate LLaVA-1.5-7B on GQA, TextVQA, and COCO-ObjExist, and additionally evaluate Qwen2.5-VL-7B on GQA. For all evaluated methods, we use token-selection-only settings so that each retained visual token remains traceable to its corresponding image region. In particular, token merging is disabled in VisionZip$^\prime$.

\paragraph{LLaVA-1.5-7B.}
For LLaVA-1.5-7B, images are resized with pad-to-square preprocessing and encoded into a $24\times24$ visual-token grid, yielding 576 patch tokens. The CLS token is excluded, and patch indices follow row-major order. Pruning is applied after the vision encoder and multimodal projector and before the language model.

\paragraph{Qwen2.5-VL-7B.}
For Qwen2.5-VL-7B~\cite{bai2025qwen25vltechnicalreport}, visual preprocessing differs from LLaVA's fixed-resolution setting. Qwen uses dynamic-resolution preprocessing without padding, resulting in a variable number of model-facing visual tokens across images (24--1,564 in our GQA subset). Consequently, a fixed pruning budget corresponds to different pruning ratios across examples. We map evidence bounding boxes to the processor-provided post-merge visual-token grid for each image using independent per-axis linear scaling and apply the same center-inside assignment rule used for LLaVA. All pruning operations and token counts reported for Qwen are defined over these post-merge visual tokens.

Retained visual tokens preserve their original $(h,w)$ coordinates in the full pre-pruning visual grid for M-RoPE position assignment; positions are not renumbered after pruning. During restoration, the retained and restored token indices are jointly re-sorted by their original raster positions, so restored tokens are reinserted at their original spatial locations with the corresponding M-RoPE coordinates. Special and boundary tokens are outside the pruning candidate set, and when the full visual-token count $N$ is smaller than the nominal budget $K$, all $N$ visual tokens are retained.

\subsection{Pruning Methods}
\label{app:pruning}
We compare Random, VisionZip$^\prime$, DivPrune, and AnchorPrune. Random pruning uniformly samples the retained token set using fixed random seeds. VisionZip$^\prime$ follows its attention-based token selection without token merging~\cite{yang2025visionzip}. DivPrune~\cite{alvar2025divprune} selects tokens using diversity-aware pruning, while AnchorPrune~\cite{oh2026anchorprunerelevanceanchoredcontextualexpansion} combines visual relevance with complementary token information. For Qwen2.5-VL-7B, the pruning criteria are adapted to the corresponding architecture while preserving the same token-selection setting. In particular, VisionZip$^\prime$ uses non-CLS attention centrality, whereas AnchorPrune computes question relevance from projected visual representations and instruction-token embeddings.

\subsection{Evaluation Protocol}
\label{app:evaluation_protocol}

Let $S_q$ denote the set of visual tokens retained after pruning for question $q$, and let $E_q$ denote the set of visual tokens aligned with the annotated evidence. The pruning budget $K$ refers to the number of retained tokens before any intervention. We evaluate $K\in\{64,128\}$ on GQA and $K=64$ on TextVQA and COCO-ObjExist.

We follow dataset-specific answer evaluation protocols. For GQA, we use exact-match scoring after normalizing both predictions and ground-truth answers with the standard EvalAI/VQA answer processor, including lowercasing, punctuation and article removal, number-word normalization, and contraction handling. We do not use the official GQA scorer's partial-credit handling for specific question types. For TextVQA, we use the official VQA soft-consensus score based on leave-one-out agreement over the ten human reference answers; for correctness-transition analyses, scores are binarized at 0.5. For COCO-ObjExist, we evaluate positive object-existence questions using word-level yes/no parsing, following the answer-parsing convention used by POPE~\cite{li-etal-2023-evaluating}. All predictions are generated with greedy decoding using $\texttt{temperature}=0$ and $\texttt{num\_beams}=1$ for both LLaVA-1.5-7B and Qwen2.5-VL-7B.

\subsection{Restoration Intervention}
\label{app:restoration_intervention}

For restoration analysis, we consider pruning-induced failures for which the full-token model predicts the correct answer but the pruned model predicts an incorrect answer. Starting from the same pruned token set, we construct two token-count-matched interventions. The restoration size $m$ is set to the smaller of the numbers of dropped evidence and dropped non-evidence tokens. When $m = |E_q \setminus S_q|$, all dropped evidence tokens are restored; otherwise, a random subset of dropped evidence tokens of size $m$ is restored. The matched non-evidence condition uniformly samples $m$ dropped tokens from outside $E_q$ without replacement. The two conditions therefore differ only in the identity of the restored tokens while adding the same number of visual tokens.

We define the restoration gap as the difference between answer recovery under evidence restoration and matched non-evidence restoration. Positive gaps therefore indicate that restoring annotated evidence is more effective than restoring an equal number of other visual tokens.

\begin{table*}[t]
\centering
\small
\setlength{\tabcolsep}{6pt}
\renewcommand{\arraystretch}{1.06}
\begin{tabular}{lrrrrr}
\toprule
Dataset & Candidates & Evidence-eligible & Excluded & Excl. (\%) & Final $n$ \\
\midrule
GQA & 132,062 & 117,554 & 14,508 & 10.99 & 5,000 \\
TextVQA & 5,000 & 1,349 & 3,651 & 73.02 & 1,000 \\
COCO-ObjExist & 114,652 & 67,554 & 47,098 & 41.08 & 14,712 \\
\bottomrule
\end{tabular}
\caption{Evidence-annotation filtering and final diagnostic subsets. Candidates are GQA validation questions, TextVQA validation questions, and COCO val2014 image--category positive-object-existence candidates, respectively. Excluded and Excl. (\%) refer to initial evidence-annotation filtering, not subsequent sampling. GQA and TextVQA sample 5,000 and 1,000 questions from their eligible pools. For COCO-ObjExist, 15,000 are sampled from the 67,554 unique-instance candidates, then 288 are excluded for zero patch overlap, yielding 14,712 questions (the latter exclusion is separate from the 41.08\% first-stage rate).}
\label{tab:app_filtering_stats}
\end{table*}

\begin{figure*}[t]
    \centering

    \begin{subfigure}[t]{0.32\textwidth}
        \centering
        \includegraphics[width=\linewidth]{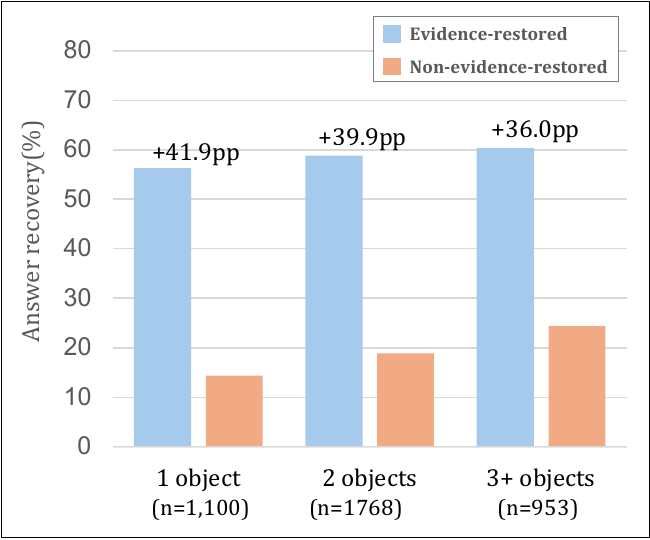}
        \caption{Object count}
        \label{fig:rq3_object}
    \end{subfigure}
    \hfill
    \begin{subfigure}[t]{0.32\textwidth}
        \centering
        \includegraphics[width=\linewidth]{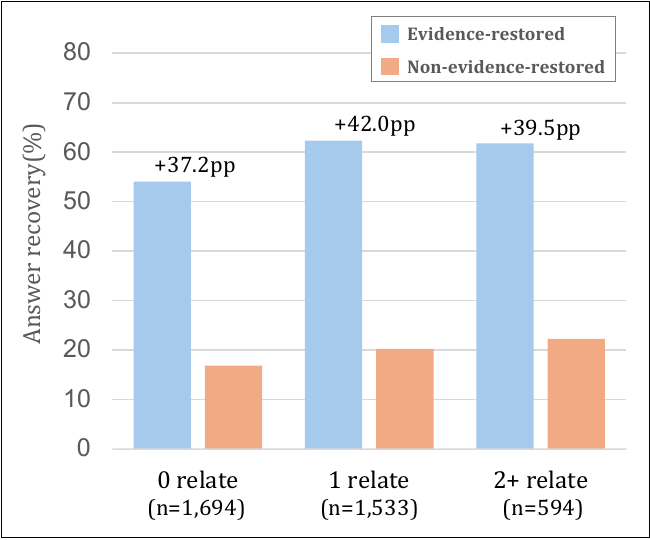}
        \caption{Relational reasoning}
        \label{fig:rq3_relation}
    \end{subfigure}
    \hfill
    \begin{subfigure}[t]{0.32\textwidth}
        \centering
        \includegraphics[width=\linewidth]{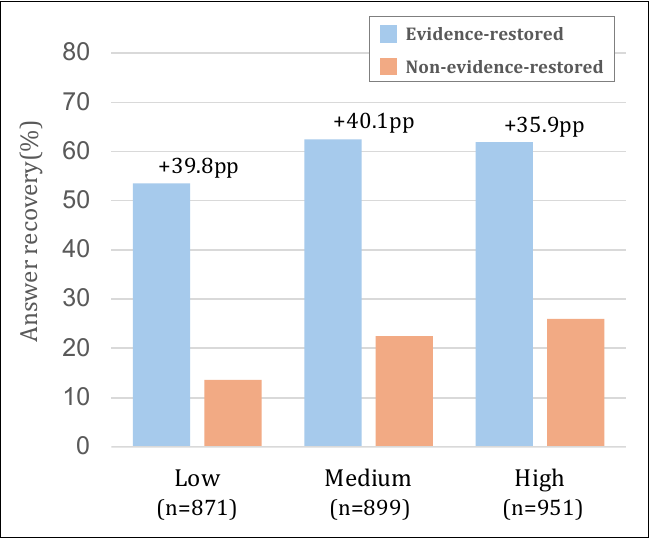}
        \caption{Spatial spread}
        \label{fig:rq3_spatial}
    \end{subfigure}

    \caption{Restoration analysis by question characteristics on GQA with LLaVA-1.5-7B.}
    \label{fig:rq3_subgroups}
\end{figure*}

\begin{table}[t]
\centering
\small
\renewcommand{\arraystretch}{1.05}

\begin{tabular}{lcccc}
\toprule
Dataset & Rem. & $n$ & Ev. & Non-Ev. \\
\midrule
TextVQA & 100\% & 537 & 43.0 & 97.8 \\
COCO-ObjExist & 100\% & 12,094 & 55.2 & 99.5 \\
\midrule
GQA & 25\%  & 3,180 & 96.5 & 98.8 \\
    & 50\%  & 2,897 & 93.6 & 98.2 \\
    & 75\%  & 2,651 & 88.3 & 98.2 \\
    & 100\% & 2,418 & 75.0 & 98.0 \\
\bottomrule
\end{tabular}

\caption{Evidence annotation validation by token-count-matched removal. Rem. denotes the fraction of annotated evidence removed. $n$ denotes full-token-correct examples eligible for score matching. Ev. and Non-Ev. denote post-removal accuracy (\%) after evidence and
score-matched non-evidence removal, respectively.}
\label{tab:evidence_validation}
\end{table}

\paragraph{Seed configuration.}
We distinguish pruning randomness from restoration randomness.
For LLaVA-1.5-7B on GQA, RQ1 restoration uses Random pruning seed 0,
while the evidence-preservation and retention-sensitivity analyses pool three Random pruning seeds $\{0,1,2\}$. For TextVQA and COCO-ObjExist, Random pruning uses five seeds. For Qwen2.5-VL-7B on GQA, Random pruning also uses five seeds. Restoration sampling is repeated with five seeds whenever random subsampling is required.

\subsection{Evidence-Preservation Metrics}

For the main evidence-preservation analysis, we report mean evidence
retention and region survival. Evidence retention measures the fraction
of annotated evidence tokens retained after pruning. Region survival
indicates whether every annotated evidence region retains at least one
visual token. We additionally examine stricter token-level coverage
thresholds as a sensitivity analysis in Appendix~\ref{app:retention_sensitivity}.

\section{Evidence Annotation}
\label{app:evidence_annotation}

\subsection{Evidence Construction and Token Mapping}
\label{app:evidence_construction}

We construct question-relevant evidence from the native annotations available in each dataset.

\paragraph{GQA.}
For GQA, we use its scene graphs and semantic programs to identify objects that participate in the reasoning process associated with each question. Objects linked through the question program and answer are treated as object-grounded evidence. This setting enables evidence to include not only the object directly corresponding to the answer but also supporting entities required for relational reasoning.

Before subset construction, we exclude questions for which no valid referenced object can be resolved from the union of object IDs appearing in the answer annotation, question annotation, and semantic program. We also exclude cases where any resolved evidence object maps to zero visual tokens under the center-inside rule.

Rather than uniformly sampling questions at random, we construct a diagnostic subset using stratified sampling with a fixed seed of 42. We sample five disjoint strata sequentially to avoid duplicate questions: questions with exactly one evidence object ($n=1{,}250$), exactly two evidence objects ($n=1{,}250$), and three or more evidence objects ($n=938$), followed by multi-object questions whose evidence-object spatial spread falls in the bottom tertile ($n=781$) or top tertile ($n=781$) of the multi-object candidate pool. Spatial spread is defined as the mean pairwise center-to-center distance between evidence objects and is considered only for multi-object questions. This diagnostic sampling scheme is designed to cover variation in evidence quantity and spatial configuration, rather than to reproduce their natural frequency distribution in GQA.

\paragraph{TextVQA.}
For TextVQA, we focus on questions for which the canonical answer can be uniquely aligned with an annotated OCR span. The bounding region associated with the matched OCR token is treated as answer-bearing OCR evidence. Questions with ambiguous matches, multiple incompatible OCR regions, or invalid annotations are excluded.

\begin{table*}[t]
\centering
\small
\setlength{\tabcolsep}{4.2pt}
\renewcommand{\arraystretch}{1.06}
\begin{tabular}{lrrrrrrl}
\toprule
Method & Fail. $n$ & Eligible $n$ & Mean $m$ & Ev. (\%) & Non-Ev. (\%) & Gap (pp) & 95\% CI \\
\midrule

\multicolumn{8}{c}{\cellcolor{gray!15}\textit{GQA, pruning budget $K=128$}} \\
Random & 479 & 479 & 62.3 & 61.3 & 16.1 & 45.2 & [40.3, 50.1] \\
VisionZip$^\prime$ & 430 & 417 & 59.6 & 54.7 & 16.7 & 38.0 & [33.2, 42.9] \\
DivPrune & 350 & 345 & 56.8 & 49.2 & 16.3 & 32.9 & [27.5, 38.2] \\
AnchorPrune & 311 & 288 & 58.5 & 40.3 & 19.2 & 21.2 & [15.5, 26.8] \\
\midrule

\multicolumn{8}{c}{\cellcolor{gray!15}\textit{GQA, pruning budget $K=64$}} \\
Random & 709 & 709 & 71.8 & 69.5 & 18.4 & 51.1 & [47.2, 55.0] \\
VisionZip$^\prime$ & 680 & 669 & 76.6 & 65.9 & 21.7 & 44.2 & [40.1, 48.2] \\
DivPrune & 504 & 500 & 68.0 & 59.4 & 23.1 & 36.3 & [31.5, 41.2] \\
AnchorPrune & 426 & 414 & 75.4 & 47.5 & 18.6 & 28.9 & [23.9, 33.9] \\
\midrule

\multicolumn{8}{c}{\cellcolor{gray!15}\textit{TextVQA, pruning budget $K=64$}} \\
Random & 1,660 & 1,654 & 7.4 & 84.0 & 1.7 & 82.3 & [79.1, 85.5] \\
VisionZip$^\prime$ & 72 & 58 & 6.1 & 55.2 & 7.6 & 47.6 & [35.2, 59.7] \\
DivPrune & 118 & 113 & 5.6 & 68.1 & 1.9 & 66.2 & [57.7, 74.7] \\
AnchorPrune & 60 & 45 & 6.1 & 51.1 & 5.3 & 45.8 & [29.8, 61.3] \\
\midrule

\multicolumn{8}{c}{\cellcolor{gray!15}\textit{COCO-ObjExist, pruning budget $K=64$}} \\
Random & 14,857 & 14,818 & 20.0 & 93.4 & 7.9 & 85.5 & [84.7, 86.3] \\
VisionZip$^\prime$ & 2,554 & 2,527 & 47.7 & 88.2 & 11.3 & 76.9 & [75.3, 78.4] \\
DivPrune & 675 & 666 & 33.0 & 85.6 & 13.3 & 72.3 & [69.0, 75.4] \\
AnchorPrune & 251 & 239 & 44.0 & 60.0 & 18.1 & 41.9 & [35.2, 48.5] \\
\bottomrule
\end{tabular}
\caption{Detailed token-count-matched restoration results with LLaVA-1.5-7B. Fail. $n$ counts pruning-induced failures before restoration eligibility filtering; Eligible $n$ counts failures with at least one dropped evidence token and enough dropped non-evidence tokens to construct the matched condition. Mean $m$ is the mean number of restored tokens in each arm. Ev. and Non-Ev. denote absolute answer recovery on the eligible failures, and Gap is their difference in percentage points. The 95\% CIs are paired cluster-bootstrap intervals (10,000 resamples), clustered by question for GQA/TextVQA and by image for COCO-ObjExist. Random uses pruning seed 0 for GQA and pools five pruning seeds for TextVQA/COCO-ObjExist. Full-token accuracies are 68.8\% (GQA), 53.7\% (TextVQA), and 84.99\% (COCO-ObjExist).}
\label{tab:app_restoration_details}
\end{table*}
\begin{table}[t]
\centering
\footnotesize
\setlength{\tabcolsep}{3pt}
\renewcommand{\arraystretch}{1.05}
\begin{tabular}{lrrrl}
\toprule
Method & Ev. (\%) & Non-Ev. (\%) & Gap (pp) & 95\% CI \\
\midrule

\multicolumn{5}{c}{\cellcolor{gray!15}\textit{Pruning budget $K=128$}} \\
Random & 64.3 & 19.3 & 45.0 & [39.8, 50.1] \\
VisionZip$^\prime$ & 67.7 & 17.4 & 50.3 & [40.5, 59.7] \\
DivPrune & 66.3 & 15.4 & 50.9 & [40.8, 60.5] \\
AnchorPrune & 70.1 & 14.7 & 55.4 & [45.8, 64.6] \\
\midrule

\multicolumn{5}{c}{\cellcolor{gray!15}\textit{Pruning budget $K=64$}} \\
Random & 71.6 & 20.5 & 51.1 & [47.2, 54.9] \\
VisionZip$^\prime$ & 80.1 & 18.6 & 61.5 & [55.3, 67.3] \\
DivPrune & 75.9 & 19.3 & 56.6 & [50.0, 62.9] \\
AnchorPrune & 77.2 & 12.4 & 64.8 & [58.6, 70.6] \\
\bottomrule

\end{tabular}
\caption{Token-count-matched restoration on GQA with Qwen2.5-VL-7B. Ev. and Non-Ev. denote absolute answer-recovery rates; Gap is their difference in percentage points. The 95\% CIs are paired, question-clustered percentile bootstrap intervals with 10,000 resamples. Random pools five pruning seeds and is clustered at the question level. VisionZip$^\prime$ denotes the token-selection-only variant with pruning-stage token merging disabled.}
\label{tab:app_rq1_qwen}
\end{table}

\paragraph{COCO-ObjExist.}
We construct positive object-existence questions from COCO val2014~\cite{lin2014microsoft},
excluding images used by the official POPE benchmark~\cite{li-etal-2023-evaluating}. Questions follow the textual template used by POPE, while object sampling and subset construction are defined independently. We retain uniquely instantiated target objects, shuffle eligible examples, and apply a per-category cap, yielding 14,712 questions. The annotated bounding box of the queried object is used as visual evidence.

\paragraph{Token Mapping.}
After filtering, the resulting evidence-analysis subsets contain
5,000 GQA questions, 1,000 TextVQA questions, and
14,712 COCO-ObjExist questions.

Each annotated region is mapped to the model-specific visual-token grid after image preprocessing. A visual token is considered evidence if the center of its corresponding image patch falls within an annotated evidence region. This produces the token-level evidence set $E_q$ used throughout the pruning and intervention analyses.

\paragraph{Filtering statistics.}
Tab.~\ref{tab:app_filtering_stats} summarizes the annotation-filtering and diagnostic-sampling procedures. Evidence filtering retains 117,554 of 132,062 GQA questions, 1,349 of 5,000 TextVQA questions, and 67,554 of 114,652 COCO-ObjExist candidates. The final evaluation subsets are subsequently constructed through dataset-specific sampling. Importantly, questions not selected during sampling are not counted as annotation exclusions.

\subsection{Evidence Annotation Validation}
\label{app:evidence_validation}

To validate the functional relevance of the constructed evidence regions, we perform controlled removal experiments with LLaVA-1.5-7B on examples answered correctly with the full visual tokens. We compare removal of annotated evidence tokens against removal of the same number of score-matched non-evidence tokens.

For score matching, we reuse VisionZip$^\prime$'s CLS-attention-sum importance score computed before top-$K$ selection. Scores are converted to percentile ranks, and each evidence token is greedily matched without replacement to the closest-ranked non-evidence token within a 0.10 caliper. Examples for which all evidence tokens cannot be matched are excluded from the score-matched condition.

As shown in Tab.~\ref{tab:evidence_validation}, removing annotated evidence causes substantially larger degradation than removing score-matched non-evidence tokens. The contrast is particularly pronounced for TextVQA and COCO-ObjExist. On GQA, performance decreases progressively as a larger fraction of annotated evidence is removed, whereas matched non-evidence removal has only a limited effect.

These results support the functional relevance of our evidence annotations, without assuming that they capture all visual information that may contribute to prediction.

\section{Additional Analysis}
\subsection{Detailed Restoration Results}
\label{app:rq1_detailed}
Tab.~\ref{tab:app_restoration_details} reports restoration-eligible counts, mean restoration sizes, absolute recovery rates, restoration gaps, and 95\% confidence intervals. 
Restoration eligibility requires at least one dropped evidence token and at least one dropped non-evidence token, with the restoration size defined in Appendix~\ref{app:restoration_intervention}. Nearly all evidence-loss failures satisfy these conditions: 100\% on GQA and TextVQA and 99.6--99.9\% on COCO-ObjExist.

Confidence intervals are computed using 10,000 paired cluster-bootstrap resamples, clustered by question for GQA and TextVQA and by image for COCO-ObjExist. All primary restoration-gap intervals exclude zero.

\subsection{Qwen2.5-VL-7B Restoration Results}
\label{app:qwen_restoration}
As shown in Tab.~\ref{tab:app_rq1_qwen}, evidence restoration consistently outperforms matched non-evidence restoration across all pruning methods and budgets, with gaps of 45.0--64.8 percentage points. Paired question-clustered bootstrap confidence intervals exclude zero for all reported gaps, providing additional support for this pattern in a dynamic-resolution MLLM.

\begin{table}[t]
\centering
\small
\setlength{\tabcolsep}{3pt}
\renewcommand{\arraystretch}{1.05}
\begin{tabular}{l cccc}
\toprule
\multirow{2}{*}{Method}
& \multicolumn{4}{c}{Retention below threshold (\%)} \\
\cmidrule(lr){2-5}
& $<25$ & $<50$ & $<75$ & $<100$ \\
\midrule

\multicolumn{5}{c}{\cellcolor{gray!15}\textit{Pruning Budget $K=128$}} \\
Random$^\dagger$ & 67.6 & 97.1 & 99.6 & 99.7 \\
VisionZip$^\prime$\,{\scriptsize \texttt{(CVPR25)}} & 15.8 & 71.4 & 88.8 & 94.5 \\
DivPrune\,{\scriptsize \texttt{(CVPR25)}}         & 11.5 & 83.7 & 96.8 & 98.0 \\
AnchorPrune\,{\scriptsize \texttt{(ECCV26)}}      & 7.2  & 63.6 & 85.8 & 93.3 \\
\midrule

\multicolumn{5}{c}{\cellcolor{gray!15}\textit{Pruning Budget $K=64$}} \\
Random$^\dagger$ & 96.1 & 99.1 & 99.9 & 99.9 \\
VisionZip$^\prime$\,{\scriptsize \texttt{(CVPR25)}} & 65.8 & 87.7 & 94.4 & 96.9 \\
DivPrune\,{\scriptsize \texttt{(CVPR25)}}         & 80.5 & 95.4 & 98.8 & 99.1 \\
AnchorPrune\,{\scriptsize \texttt{(ECCV26)}}     & 52.7 & 82.1 & 92.0 & 95.4 \\
\bottomrule
\end{tabular}

\caption{
Retention-threshold sensitivity among correct GQA predictions with LLaVA-1.5-7B.
Entries denote the percentage of correct predictions with evidence-token retention below each threshold.
$^\dagger$ Random aggregates results over three pruning seeds.
}
\label{tab:retention_sensitivity}
\end{table}
\subsection{Retention-Threshold Sensitivity}
\label{app:retention_sensitivity}
To avoid relying on the strict requirement of full token-level evidence coverage, we additionally evaluate the fraction of correct predictions whose evidence retention falls below multiple thresholds. As shown in Tab.~\ref{tab:retention_sensitivity}, partial evidence coverage remains common among correct predictions, particularly at $K=64$, while $K=128$ reduces severe evidence loss. This pattern is not specific to the 100\% coverage criterion.

\subsection{Analysis by Question Characteristics}
\label{app:rq3_subgroups}
We analyze the RQ1 restoration gap on GQA by evidence-object count,
relational structure, and spatial spread using scene-graph and
semantic-program annotations.

As shown in Fig.~\ref{fig:rq3_subgroups}, the restoration gap
decreases as the number of evidence objects increases, from 41.9 pp
for single-object questions to 39.9 pp for two-object questions and
36.0 pp for questions involving three or more objects.

Relational structure shows a clearer pattern. Questions containing at least one \texttt{relate} operation show larger restoration gaps than non-relational questions, while additional relation steps do not further increase the gap. Thus, the presence of relational reasoning appears more important than relation depth itself.

Spatial spread shows no clear monotonic association with the restoration gap; the gap peaks at medium spread and decreases for highly dispersed evidence. Overall, evidence sensitivity varies across question characteristics, with relational structure and evidence quantity showing more systematic variation than spatial spread. These results suggest that the structural role of evidence, particularly in relational questions, may be relevant when designing pruning criteria.

\subsection{Graded Evidence-Drop Analysis}
\label{app:graded_evidence_drop}
\begin{table*}[t]
\centering
\small
\setlength{\tabcolsep}{5pt}
\renewcommand{\arraystretch}{1.06}
\begin{tabular}{lrrrrrl}
\toprule
Method & Fail. $n$ & Any Ev.-Drop (\%) & Mean Drop (\%) & Median (\%) & Full Drop (\%) & 95\% CI (mean) \\
\midrule
\multicolumn{7}{c}{\cellcolor{gray!15}\textit{GQA, pruning budget $K=128$}} \\
Random & 479 & 100.0 & 77.5 & 76.6 & 8.4 & [76.5, 78.5] \\
VisionZip$^\prime$ & 430 & 97.0 & 65.9 & 70.2 & 5.3 & [63.8, 67.8] \\
DivPrune & 350 & 98.6 & 63.9 & 66.5 & 2.9 & [62.2, 65.5] \\
AnchorPrune & 311 & 92.6 & 55.0 & 60.8 & 1.9 & [52.4, 57.6] \\
\midrule
\multicolumn{7}{c}{\cellcolor{gray!15}\textit{GQA, pruning budget $K=64$}} \\
Random & 709 & 100.0 & 89.4 & 88.9 & 16.4 & [88.9, 90.0] \\
VisionZip$^\prime$ & 680 & 98.4 & 80.9 & 84.2 & 11.2 & [79.6, 82.2] \\
DivPrune & 504 & 99.2 & 81.7 & 83.7 & 6.9 & [80.6, 82.8] \\
AnchorPrune & 426 & 97.2 & 71.0 & 78.7 & 4.0 & [68.9, 73.0] \\
\midrule
\multicolumn{7}{c}{\cellcolor{gray!15}\textit{TextVQA, pruning budget $K=64$}} \\
Random & 1,660 & 99.6 & 94.4 & 100.0 & 67.8 & [93.9, 95.0] \\
VisionZip$^\prime$ & 72 & 80.6 & 53.4 & 50.0 & 19.4 & [45.5, 61.4] \\
DivPrune & 118 & 95.8 & 66.3 & 66.7 & 16.1 & [62.0, 70.5] \\
AnchorPrune & 60 & 75.0 & 46.5 & 50.0 & 6.7 & [37.9, 54.9] \\
\midrule
\multicolumn{7}{c}{\cellcolor{gray!15}\textit{COCO-ObjExist, pruning budget $K=64$}} \\
Random & 14,857 & 99.8 & 94.5 & 100.0 & 56.4 & [94.3, 94.7] \\
VisionZip$^\prime$ & 2,554 & 99.1 & 91.1 & 96.1 & 42.2 & [90.5, 91.6] \\
DivPrune & 675 & 98.8 & 83.3 & 85.7 & 17.8 & [82.1, 84.5] \\
AnchorPrune & 251 & 95.6 & 71.8 & 81.1 & 8.4 & [68.7, 74.9] \\
\bottomrule
\end{tabular}
\caption{Graded evidence loss among all pruning-induced failures with LLaVA-1.5-7B. Any Ev.-Drop is the fraction of failures with at least one dropped evidence token. Mean Drop and Median denote the fraction $|E_q\setminus S_q|/|E_q|$ (in percent); Full Drop denotes the percentage of failures where all annotated evidence tokens were dropped. The 95\% CIs cover the mean evidence-drop fraction using 10,000 cluster-bootstrap resamples (questions for GQA/TextVQA and images for COCO-ObjExist). Random uses pruning seed 0 for GQA and five seeds for TextVQA/COCO-ObjExist.}
\label{tab:app_evidence_drop}
\end{table*}

To complement the binary Any Ev.-Drop metric, we measure the fraction of annotated evidence tokens removed in each pruning-induced failure:
\[
\mathrm{DropFrac}(q)
=\frac{|E_q\setminus S_q|}{|E_q|}.
\]
As shown in Table~\ref{tab:app_evidence_drop}, graded evidence loss varies substantially across pruning methods even when Any Ev.-Drop approaches 100\%. On GQA at $K=64$, AnchorPrune loses 71.0\% of annotated evidence on average, compared with 80.9\% for VisionZip$^\prime$ and 81.7\% for DivPrune. Increasing the budget to $K=128$ reduces these fractions, while the binary metric remains relatively high.

\begin{table*}[t]
\centering
\small
\setlength{\tabcolsep}{4pt}
\renewcommand{\arraystretch}{1.06}
\begin{tabular}{lrrrrrl}
\toprule
Method & Control $n$ & Ev. Drop (\%) & Random-Set Drop (\%) & $\Delta$ (pp) & Random-Set Any-Drop (\%) & 95\% CI ($\Delta$) \\
\midrule

\multicolumn{7}{c}{\cellcolor{gray!15}\textit{GQA, pruning budget $K=128$}} \\
Random & 479 & 77.5 & 78.3 & -0.9 & 99.5 & [-1.9, 0.2] \\
VisionZip$^\prime$ & 430 & 65.9 & 79.9 & -14.1 & 99.7 & [-16.2, -12.0] \\
DivPrune & 350 & 63.9 & 80.2 & -16.3 & 99.7 & [-18.0, -14.7] \\
AnchorPrune & 311 & 55.0 & 80.8 & -25.8 & 99.5 & [-28.4, -23.2] \\
\midrule

\multicolumn{7}{c}{\cellcolor{gray!15}\textit{GQA, pruning budget $K=64$}} \\
Random & 709 & 89.4 & 89.0 & 0.4 & 99.7 & [-0.2, 1.0] \\
VisionZip$^\prime$ & 680 & 80.9 & 90.4 & -9.5 & 99.9 & [-10.9, -8.2] \\
DivPrune & 504 & 81.7 & 89.9 & -8.2 & 99.8 & [-9.3, -7.1] \\
AnchorPrune & 426 & 71.0 & 91.0 & -20.0 & 99.8 & [-22.0, -18.0] \\
\midrule

\multicolumn{7}{c}{\cellcolor{gray!15}\textit{TextVQA, pruning budget $K=64$}} \\
Random & 1,660 & 94.4 & 88.8 & 5.6 & 98.3 & [5.1, 6.2] \\
VisionZip$^\prime$ & 72 & 53.4 & 89.4 & -36.0 & 98.9 & [-44.1, -27.9] \\
DivPrune & 118 & 66.3 & 89.1 & -22.7 & 98.8 & [-27.1, -18.5] \\
AnchorPrune & 60 & 46.5 & 89.0 & -42.5 & 98.6 & [-51.0, -34.2] \\
\midrule

\multicolumn{7}{c}{\cellcolor{gray!15}\textit{COCO-ObjExist, pruning budget $K=64$}} \\
Random & 14,849 & 94.5 & 88.8 & 5.7 & 98.9 & [5.5, 5.9] \\
VisionZip$^\prime$ & 2,549 & 91.1 & 89.3 & 1.7 & 99.6 & [1.1, 2.3] \\
DivPrune & 674 & 83.3 & 89.2 & -5.9 & 99.3 & [-7.1, -4.7] \\
AnchorPrune & 250 & 71.8 & 90.0 & -18.2 & 99.7 & [-21.4, -15.0] \\
\bottomrule

\end{tabular}
\caption{Size-matched random non-evidence-token-set control among pruning-induced failures with LLaVA-1.5-7B. Random-set token groups are sampled from the non-evidence pool with size matched to the annotated evidence set, capped by the available non-evidence pool. $\Delta$ is observed evidence drop minus random-set drop (pp); its 95\% CI uses paired cluster bootstrap with 10,000 resamples. The random-set drop and Any-Drop estimates use 200 token-set draws per failure. This is an offline token-set diagnostic, not an additional model-inference intervention. Rows with no available non-evidence pool are excluded from Control $n$.}
\label{tab:app_random_set_control}
\end{table*}
\paragraph{Size-matched random-set control.}
To examine whether high evidence-loss prevalence is driven by evidence-set size, we compare annotated evidence tokens with randomly sampled non-evidence token sets of matched size. As shown in Table~\ref{tab:app_random_set_control}, the random-set Any-Drop rate is close to saturation across settings. However, learned pruning methods generally remove smaller fractions of annotated evidence than of size-matched random tokens. For example, on GQA at $K=64$, AnchorPrune removes 71.0\% of evidence tokens compared with 91.0\% of random-set tokens. This indicates that graded evidence loss provides information beyond the binary prevalence measure.

\end{document}